\documentclass[runningheads]{llncs}

\usepackage[T1]{fontenc}

\usepackage{booktabs}
\usepackage{newtxtext}       
\usepackage[varvw]{newtxmath}

\usepackage{hyperref}
\usepackage{array}

\usepackage{graphicx}

\usepackage{color}

\makeatletter
\@ifundefined{iflatexml}{\newif\iflatexml}{}
\makeatother

\begin{document}

\title{Open for All, Fit for One: LLM-Embeddings of Procurement Eligibility Requirements as Ex-Ante Corruption Risk Signal}

\titlerunning{Open for All, Fit for One}
\authorrunning{A. Longobucco et al.}

\iflatexml
\author{Andrea~Longobucco\inst{1}\textsuperscript{$\star$}\orcidID{0009-0005-4721-8976} \and
Federico~Ravenda\inst{2}\textsuperscript{$\star$}\orcidID{0009-0004-1421-252X} \and
Felix~Alshut\inst{3}\orcidID{0009-0003-3834-2161} \and
Mihaly~Fazekas\inst{4}\orcidID{0000-0002-8477-3961} \and
Javier~Garcia-Bernardo\inst{5}\orcidID{0000-0002-6119-1790} \and
Daniele~Montagnani\inst{6}\orcidID{0009-0004-9957-2320} \and
Andrea~Raballo\inst{7}\orcidID{0000-0003-3709-4111} \and
Antonietta~Mira\inst{8}\orcidID{0000-0002-5609-7935} \and
Joras~Ferwerda\inst{9}\orcidID{0000-0002-8834-7935}}
\institute{Utrecht University School of Economics, Utrecht, The Netherlands\\
\email{a.longobucco@uu.nl} \and
Università della Svizzera italiana, Lugano, Switzerland\\
\email{federico.ravenda@usi.ch} \and
Utrecht University School of Economics, Utrecht, The Netherlands\\
\email{j.f.alshut@uu.nl} \and
Central European University, Vienna, Austria\\
\email{FazekasM@ceu.edu} \and
Faculty of Social and Behavioural Sciences, Utrecht University, Utrecht, The Netherlands\\
\email{j.garciabernardo@uu.nl} \and
Università della Svizzera italiana, Lugano, Switzerland\\
\email{daniele.montagnani@usi.ch} \and
Università della Svizzera italiana, Lugano, Switzerland\\
\email{andrea.raballo@usi.ch} \and
Università della Svizzera italiana, Lugano, Switzerland\\
\email{antonietta.mira@usi.ch} \and
Utrecht University School of Economics, Utrecht, The Netherlands\\
\email{j.ferwerda@uu.nl}}
\else
\author{Andrea~Longobucco\inst{1}\textsuperscript{$\star$}\orcidID{0009-0005-4721-8976} \and
Federico~Ravenda\inst{2}\textsuperscript{$\star$}\orcidID{0009-0004-1421-252X} \and
Felix~Alshut\inst{1}\orcidID{0009-0003-3834-2161} \and
Mihaly~Fazekas\inst{3}\orcidID{0000-0002-8477-3961} \and
Javier~Garcia-Bernardo\inst{4}\orcidID{0000-0002-6119-1790} \and
Daniele~Montagnani\inst{2}\orcidID{0009-0004-9957-2320} \and
Andrea~Raballo\inst{2}\orcidID{0000-0003-3709-4111} \and
Antonietta~Mira\inst{2}\orcidID{0000-0002-5609-7935} \and
Joras~Ferwerda\inst{1}\orcidID{0000-0002-8834-7935}}
\institute{Utrecht University School of Economics, Utrecht, The Netherlands\\
\email{\{a.longobucco,j.f.alshut,j.ferwerda\}@uu.nl} \and
Università della Svizzera italiana, Lugano, Switzerland\\
\email{\{federico.ravenda,antonietta.mira,}\\ \email{andrea.raballo,daniele.montagnani\}@usi.ch} \and
Central European University, Vienna, Austria\\
\email{FazekasM@ceu.edu} \and
Faculty of Social and Behavioural Sciences, Utrecht University, Utrecht, The Netherlands\\
\email{j.garciabernardo@uu.nl}}
\fi

\maketitle
{\renewcommand\thefootnote{}\footnotetext{$^{\star}$~These authors contributed equally.}}

\begin{abstract}
Corruption in public procurement is mostly detected ex-post after a contract has been awarded. Yet the manipulation often takes place earlier, when eligibility requirements are tailored to the bribing firm. This may lead to single bidding, a widely used red flag for corruption risk. We test whether such manipulation can be detected ex-ante before firms apply. We use data on 4,718 Estonian open procurement procedures and combine structured metadata with textual data specifying the eligibility requirements.
We encode the requirement texts with Qwen3-Embedding-8B, a state-of-the-art multilingual embedding model, and assess structured, text-only and combined feature sets across five classifiers, trained on earlier years and evaluated on later ones (2020–2022). We find that text embeddings increase the ROC-AUC significantly by up to 0.25 when comparing tenders in the same sector, where structured data alone cannot discriminate. This demonstrates that tender documents contain early-warning signals that can help prioritize monitoring and audits.


\end{abstract}

\section{Introduction}
\label{sec:intro}

The public procurement market represents around 16\% of GDP in the European Union (around EUR 2.6 trillion).\footnote{European Commission. Public procurement. \url{https://single-market-economy.ec.europa.eu/single-market/public-procurement_en}.} 
Over recent years, it has become less competitive with more than 40\% of tenders receiving only a single bid in 2021.\footnote{\label{fn:eca}European Court of Auditors. 2023. Public procurement in the EU. Special report 28, 2023. \url{https://doi.org/10.2865/04787}.}
This increases the risk of fraudulent behavior like corruption. It is estimated that related losses amounted to about EUR 30 billion in public funds from 2016 to 2021 alone.\footnote{European Parliament Research Service. 2023. Stepping up the EU’s efforts to tackle corruption: cost of non-Europe report. \url{https://doi.org/10.2861/796351}.}

Unlike many other financial compliance processes, public procurements are mainly assessed ex-post, after being  awarded. However, corruption can occur very early if a firm and contracting authority collude and tailor the requirements of the tender to be so restrictive that only one firm can realistically fulfill them. This deters other firms from participating and effectively eliminates competition. In a 2023 survey, 40\% of respondents named restrictive criteria as a reason for such `single bidding' scenarios.\textsuperscript{\ref{fn:eca}}

Therefore, `single bidding' is commonly used as a red flag for potentially corrupt tenders~\cite{fazekas_uncovering_2020,ferwerda_corruption_2017}. Instead of identifying single bidding ex-post when it can be observed, an emerging stream of literature tries to predict it ex ante as an early warning system for potential corruption risk~\cite{acikalin_how_2024,peppes_ai-driven_2026,rabuzin_prediction_2019}. If a tender was manipulated, the call for tenders and eligibility requirements might already carry a valuable signal for monitoring and audit.

We add to this literature by assessing the ex-ante predictive power that tender metadata and textual documents have for the likelihood of a single-bid outcome. Our analysis is based on 4,718 Estonian tenders. We use the unfilled self-declaration forms that list detailed technical and financial eligibility requirements for bidding firms. Unlike previous studies, we represent these documents through embeddings from a large language model and evaluate predictions out of time, training on earlier tenders and testing on later ones, as a risk-scoring tool would be used in practice. To the best of our knowledge, this is also the first study to compare several learning algorithms across structured, textual and combined feature sets against a zero-shot LLM benchmark that receives no task-specific training.

We find that models based on text embeddings improve single bidding predictions significantly across algorithms. The likelihood of identifying tenders ex ante at publication stage, which will end up with a single bid later, is on average 2.6 times higher than by random selection. While models based on structured data classify tenders mainly based on their sector, semantic models are much better at identifying single bidding on the tender-level, also within sectors. This makes them particularly useful for heterogeneous sectors, like services, and during volatile times, like the Covid-pandemic. Our models outperform a zero-shot LLM classifier by a wide margin, showing that pre-trained LLMs are not able to predict single-bidding risk without task-specific training. This underlines the difficulty of the task: the signal is subtle and only emerges when a model learns from historical tender outcomes.

Our approach can serve as an early warning system of potential corruption risk for oversight bodies and audit institutions. 
As part of a human-in-the-loop approach, the machine learning approach can help prioritize tenders for manual auditing. 
The developed methods can serve as a starting point for future work that leverages public procurement data once it becomes more broadly accessible across the European Union.

\section{Related Work}
\label{sec:related}

Our analysis extends two main strands of previous work that assess the predictive power of procurement information for potential corruption and integrity risks. Contributions use either structured metadata~\cite{decarolis_corruption_2022,gallego_preventing_2021,salazar_vigia_2024} or textual data~\cite{acikalin_how_2024,benoit_methodology_2026,peppes_ai-driven_2026,rabuzin_prediction_2019}. Previous studies on textual data use sparse lexical features (TF-IDF n-grams) with linear or tree-based classifiers~\cite{benoit_methodology_2026,rabuzin_prediction_2019} or fine-tuned encoder-only transformers (BERT-family)~\cite{acikalin_how_2024,peppes_ai-driven_2026}, while we introduce dense embeddings from an LLM-based model (Qwen3-Embedding-8B). 

The approach closest to ours is that of Rabuzin and Modrušan~\cite{rabuzin_prediction_2019}, who extract text from 15,800 Croatian tenders. Like in our approach, these text passages contain the technical and professional requirements all bidding firms need to satisfy. Using Term Frequency-Inverse Document Frequency (TF-IDF), they achieve a ROC-AUC of 0.56--0.59 at predicting single bidding based on ex-ante information in 10-fold cross-validation. Our approach instead uses state-of-the-art LLM embeddings on the entire templates, compares and combines them with structured metadata and evaluates them temporally, by training on earlier tenders and testing on later ones. 

In a follow-up study, Modrušan et al.~\cite{modrusan_improving_2020} show that extracting specific paragraphs around keywords related to bidder requirements (e.g., `minimum' or `requirement') improves the prediction of suspicious procedures. This supports our approach of leveraging the signal contained in the requirements that bidders must meet.

In a similar approach, Benoit et al.~\cite{benoit_methodology_2026} extract product descriptions, eligibility and award criteria from 82,590 Hungarian procurement contracts. Only about 16\% had a published call for tenders that included eligibility criteria. They assess what types of information can be used to predict competition restrictions, including some ex-post characteristics like days between submission deadline and award of a contract. Using TF-IDF, they find that textual data has an added benefit over structured data, which is consistent with our findings for Estonia.\footnote{When Benoit et al. include the text for the classification, random forest accuracy for single bidding rises from 0.78 to 0.84.} We go beyond this approach by specifically focusing on open procedures, using LLM embeddings and assessing the predictive performance ex ante based on temporal windows rather than on random splits.

Acikalin et al.~\cite{acikalin_how_2024} retrieve short descriptions from procurement notices rather than detailed eligibility requirements to predict a set of tender outcomes, including single bidding. They fine-tune multilingual BERT-family encoders, which, unlike TF-IDF, represent words in context. Similar to Benoit et al.~\cite{benoit_methodology_2026}, they find that textual data outperforms metadata in predicting single bidding with a still moderate F1-score of 0.436 over 0.378 for a metadata-based approach. 

Peppes et al.~\cite{peppes_ai-driven_2026} also fine-tune BERT-family models on procurement documents to predict a binary high-risk label derived from four indicators, one of which is single bidding. They achieve a ROC-AUC of 0.812--0.904. 

We instead use a substantially larger LLM-based embedding model and use embeddings as features for classical classifiers rather than fine-tuning it.

To the best of our knowledge, this is the first study that (1) uses unfilled firm self-declaration templates with (2) state-of-the-art LLM-embeddings to (3) ex ante predict single bidding by training on earlier and evaluating on later tenders, and (4) compares text-only, metadata-only, and combined models with a zero-shot LLM benchmark.

\section{Data}
\label{sec:data}

We start with a dataset of 26,486 Estonian tenders, obtained from Opentender.\footnote{Opentender: European Public Procurement Data Platform. Government Transparency Institute and DIGIWHIST Project. \url{https://opentender.eu/}.} Each tender comes with structured metadata, including a single-bidding indicator, where available.  In addition, we obtain the \textit{hankepass} from the Estonian Public Procurement Register (\textit{Riigihangete register}\footnote{\url{https://riigihanked.riik.ee}.}), a qualifying document that the contracting authority publishes with the call for tenders. It is the unfilled template of the European Single Procurement Document (ESPD), in which bidders self-declare that they meet the tender eligibility criteria.  It is generated based on the conditions set by the buyer and published as a PDF (\textit{Hankepass t\"aiendavate selgitustega}) before any bid is submitted. The unfilled version is identical for all bidders and the first ex-ante source of information in a tender. It lists potential exclusion grounds and tender-specific requirements, including economic and financial standing, technical and professional ability, relevant experience, and quality and environmental standards. To obtain the \textit{hankepass}, we first have to link each tender in Opentender to the Estonian register as they do not share an identifier. We use the register's open data, monthly XML files containing 155,643 notices published from 2017 to 2022 and match each tender to a notice of the same buyer with the same normalized title. If several notices qualify, we keep the one whose award notice names one of the tender's winners. Tenders without a title match are matched on buyer and winner in the month of the award. The notices contain a link to the procedure page, which includes the register's procedure code. Overall, we can link 18,476 of the 26,486 tenders to a procedure code. For each of them, we query the register's public REST API\footnote{Base path: \nolinkurl{https://riigihanked.riik.ee/rhr/api/public/v1}. API answers only on specific endpoints.}, which returns a list of related documents, and download the latest published version of the hankepass (but still published before any bid was submitted). For 44 older procedures without a hankepass, we download the equivalent document on exclusion grounds and qualification conditions (\textit{k\~orvaldamise alused ja kvalifitseerimistingimused}). Finally, we keep all tenders from 2019 to 2022 that were conducted as open and competitive procedures and can be matched to the national register. 46 tenders were discarded due to inconsistent dates between the sources. Of the remaining 6,213 tenders, 853 lack the single-bidding indicator and 642 are divided into several lots. We must exclude both as we otherwise cannot cleanly identify single bidding and risk oversampling general descriptions that are shared between lots of the same tender. This follows earlier work of Acikalin et al.~\cite{acikalin_how_2024}. The final sample therefore consists of 4,718 single-lot tenders, 17.1\% of which received a single bid (Table~\ref{tab:sample}).

\begin{table}[t]
  \caption{Sample construction and single-bid share by year}
  \label{tab:sample}
  \scriptsize
  \centering
  \setlength{\tabcolsep}{5pt}
  \begin{tabular}[t]{@{}lrr@{}}
    \multicolumn{3}{@{}l}{\textit{A. Sample construction}} \\
    \toprule
    Step & Tenders & Excluded \\
    \midrule
    Opentender tenders, Estonia & 26,486 & \\
    Linked to a register procedure & 18,476 & \(-\)8,010 \\
    2019--2022, open procedure & 6,259 & \(-\)12,217 \\
    Dates match the register & 6,213 & \(-\)46 \\
    Single-bid indicator available & 5,360 & \(-\)853 \\
    Single lot (analysis sample) & 4,718 & \(-\)642 \\
    \bottomrule
  \end{tabular}\hspace{3em}%
  \begin{tabular}[t]{@{}lrr@{}}
    \multicolumn{3}{@{}l}{\textit{B. Single-bidding sample}} \\
    \toprule
    Year & Tenders & Single bid \\
    \midrule
    2019 & 1,070 & 16.3\% \\
    2020 & 1,167 & 10.4\% \\
    2021 & 1,263 & 18.7\% \\
    2022 & 1,218 & 22.7\% \\
    \midrule
    Total & 4,718 & 17.1\% \\
    \bottomrule
  \end{tabular}
  \par\smallskip
  \noindent\parbox{\textwidth}{\scriptsize Register: Estonian Public Procurement Register. The third step
    keeps only the records that Opentender takes from the register, not from TED. Single bid: share
    of tenders that received one bid.}
\end{table}

Estonia is particularly suitable for our analysis as a highly digitized economy that provides free and comprehensive access to procurement documents. Unlike other countries such as Latvia or Finland,\footnote{For Latvia, see Publisko iepirkumu likums [Public Procurement Law], § 41(12) (\url{https://likumi.lv}), for Finland, see Laki julkisista hankinnoista ja käyttöoikeussopimuksista [Act on Public Procurement and Concession Contracts], \S~125(1) (\url{https://www.finlex.fi}).} it does not have a strict statutory restriction of single bidding in public procurements. As the country performs well on popular corruption indicators\footnote{In 2022, Estonia received rank 14 of 180 in the Corruption Perceptions Index (see \url{https://www.transparency.org/en/cpi/2022}) and in 2021, it received rank 12 of 114 in the Index of Public Integrity by Mungiu-Pippidi and Dadašov~\cite{mungiu-pippidi_measuring_2016} (see \url{https://corruptionrisk.org/ipi-ranking/}.)}, we expect corruption to be an exception rather than a systemic issue. This should make it easier to distinguish potentially corrupt tenders from legitimate ones.

\section{Methods}
\label{sec:method}

These research questions guided the design and implementation of our experiments:

\textbf{(RQ1)} Can single bidding be anticipated based on the information that is available when a tender is published, and with which predictive power?

\textbf{(RQ2)} Does the text of tender documents improve the ex-ante prediction of single bidding beyond tabular metadata?

\textbf{(RQ3)} How do different algorithms affect the performance and stability of the predictions? How robust and reliable are AI-based tools?
 
\textbf{(RQ4)} Can general-purpose LLMs, used zero-shot, assess single-bidding risk from tender documentation, and how does their performance compare to supervised models?

\subsection{Tender representation}
\label{sec:text-embedding}

The full text of each tender is encoded with Qwen3-Embedding-8B, a state-of-the-art text embedding model with 8 billion parameters. We chose it for two reasons. First, it is among the best-performing embedding models on the Massive Text Embedding Benchmark (MTEB) leaderboard\footnote{\href{https://huggingface.co/spaces/mteb/leaderboard}{https://huggingface.co/spaces/mteb/leaderboard}}. Its multilingual training, covering more than 100 languages, matters because the tender documents are written in Estonian, a language that English-centric models represent poorly. Second, it accepts inputs of up to 32,768 tokens. This context window is sufficient to encode the entire textual content of each \textit{hankepass} without truncation or chunking. The resulting representation reflects the document as a whole, including exclusion grounds and qualification requirements that often appear later in the text. Each \textit{hankepass} is thus mapped to a single 4,096-dimensional vector, in which documents with similar content lie close to each other. The embedding dimensions are standardized. Because all tender documents are published before bids are submitted, the vectors carry only ex-ante information.

\subsection{Training and evaluation of the supervised models}
\label{sec:shallow-training}

To explore \textbf{(RQ1)} and \textbf{(RQ2)}, we assess the performance of machine learning models in predicting single-bidding outcomes. We compare three different input configurations, covering only information available already before any bid is submitted:
\begin{enumerate}
    \item \emph{tabular only (TAB)}: structured metadata, including the CPV division (one-hot encoded), buyer type and NUTS region (also one-hot encoded), and estimated contract value ($\log(x+1)$-transformed and standardized, missing entries set to zero and flagged by a dedicated indicator);
    \item \emph{embeddings only (EMB)}: the 4,096-dimensional document embedding;
    \item \emph{combined (TAB+EMB)}: both sets of covariates.
\end{enumerate}

\begin{figure*}[tb] 
    \centering
    \includegraphics[width=.8\linewidth]{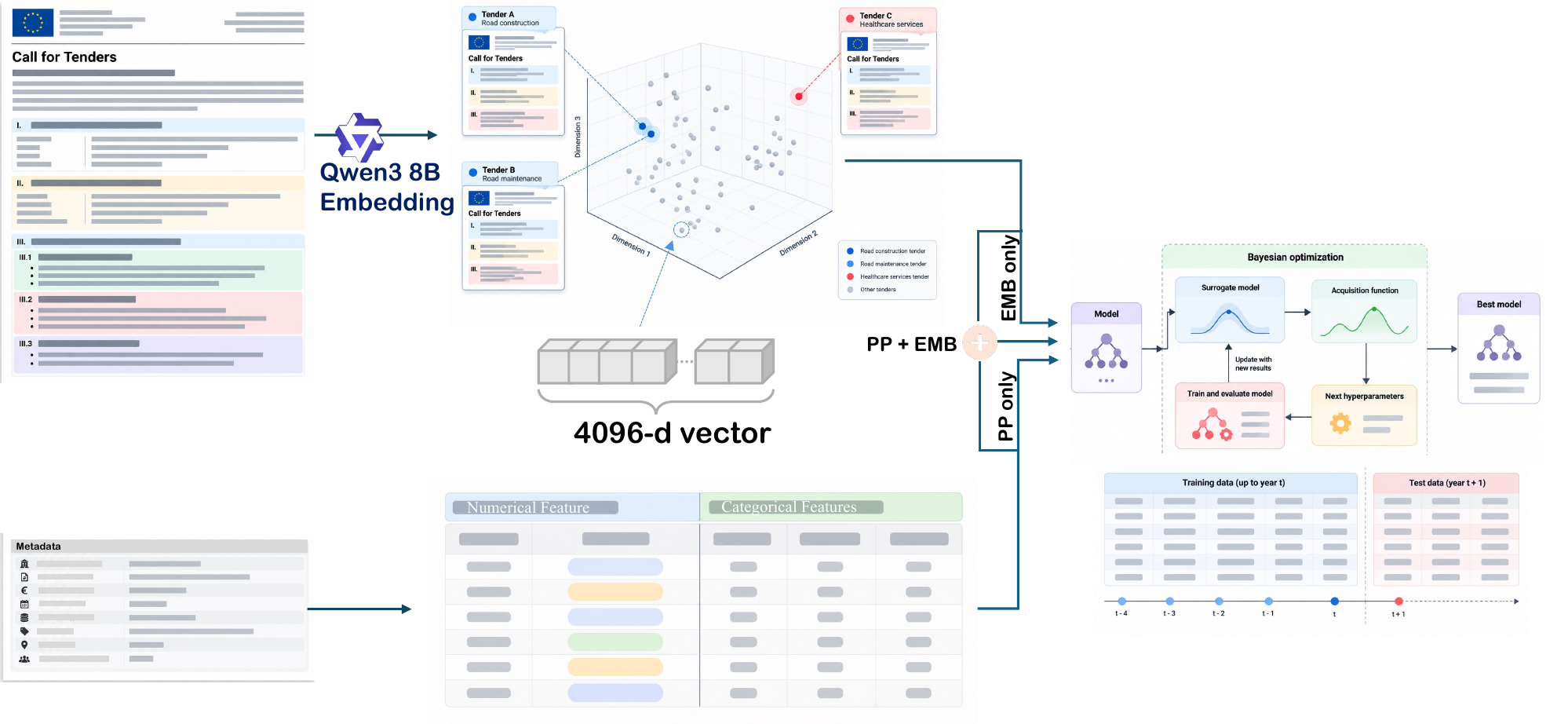}
    \caption{Overview of the machine learning modelling pipeline.}
    \label{overv_ml}
\end{figure*}

To answer \textbf{(RQ3)}, we benchmark five machine learning classifiers: an elastic-net regularized logistic regression, a random forest, XGBoost, LightGBM and a multilayer perceptron (MLP) (see Figure~\ref{overv_ml} for a visual overview of the pipeline).

To mimic the conditions under which a risk-scoring tool would be deployed, we use an expanding-window design in which models are trained on earlier tenders and evaluated on later ones. In the first iteration, the models are trained on 2019 and tested on 2020. Next, they are trained on 2019-2020 and tested on 2021 and finally trained on 2019-2021 and tested on 2022. In each iteration, and for each model and input configuration, hyperparameters are selected through Bayesian optimization (optimized for ROC-AUC) with a Tree-structured Parzen Estimator, using a budget of 40 trials. Each trial is scored by stratified three-fold cross-validation within the training years only. 

We use the ROC-AUC as the primary metric because it reflects how an ex-ante risk score is used. An oversight body ranks and inspects tenders as capacity allows. Capacity is unknown in advance and varies between authorities, so a fixed threshold may label too few or too many tenders to process. The ROC-AUC instead evaluates the entire ranking rather than a single cut-off point and indicates the probability that a randomly selected single-bid tender will score higher than a randomly selected competitive tender. For completeness, we also report accuracy, precision, recall and F1, which require the scores to be turned into flags. Since each model is applied to the year after its training years, we assume that the single-bid share of that year equals the share observed in training, as an oversight body would when planning its audits. Each model therefore flags its highest-scoring tenders, up to the single-bid share of the training years. For instance, models trained on 2019 (with a 16.3\% single-bid share) flag 16.3\% of tenders in 2020. 

All preprocessing steps (encoding and standardization) are fitted inside each fold, so that no information from validation or test data leaks into training. The best configuration is then refitted on the full training set and evaluated once on the held-out test year. Comparing the configurations works as an ablation. The difference in out-of-sample performance between the two single-source configurations,
\begin{equation}
\Delta_{t} \;=\; \text{AUC}_{t}^{\,\text{EMB}} \;-\; \text{AUC}_{t}^{\,\text{TAB}},
\label{eq:ablation}
\end{equation}
computed for each test year $t$ and each model, shows how much discriminative signal the tender documentation carries relative to the structured attributes. The comparison between the combined configuration and the best single-source input configuration shows whether TAB and EMB are complementary or largely redundant.

\subsection{LLMs as zero-shot classifiers}
\label{sec:zeroshot}

To answer \textbf{(RQ4)}, we assess whether general-purpose LLMs can recognise single-bidding risk without task-specific training. For this reason, we prompt two open-weight LLMs of very different scale: Gemma~3 (4B) and DeepSeek-V4.1-Flash (763B). Each model receives the self-declaration form of a tender \textit{(hankepass}) with a fixed instruction, which frames single bidding as a prediction target rather than evidence of wrongdoing. Following the mechanism that motivates our study, the model first rates the \emph{restrictiveness} of the tender on a scale from 1 to 5. It expresses to which extent the buyer-specific requirements on technical and professional ability narrow down the pool of eligible bidders, from none or minimal (1) to very few qualifying firms (5). Then it returns a probability of single bidding. The rating anchors this probability to an explicit assessment of the requirements and leaves an interpretable judgment for each tender. We use the probability as a risk score and evaluate it with the same metrics as the trained models. Since nothing is fitted to the data, this benchmark shows if the signal captured by the trained classifiers can be identified based on an LLM's prior knowledge alone, or if it emerges only when training on historical tender outcomes. Both models are run by forcing deterministic decoding (temperature 0) and with reasoning mode disabled.

\section{Results}
\label{sec:results}

\begin{table}[t]
  \caption{Performance on the test years by feature set and algorithm. ROC-AUC in each test year and averaged over years; PR-AUC, accuracy, precision, recall and F1 averaged over the three test years. Accuracy, precision, recall and F1 flag the riskiest tenders, as many as the single-bid share of the training years. TAB: structured ex-ante variables; EMB: document embeddings. Bold: best value in each column among the trained models. Random ranking: expected value of a random score. Accuracy when no tender is flagged: 0.827.}
  \label{tab:main}
  \scriptsize
  \setlength{\tabcolsep}{1.5pt}
  \begin{tabular*}{\textwidth}{@{\extracolsep{\fill}}lr<{\hphantom{\textsuperscript{*}}}r<{\hphantom{\textsuperscript{*}}}r<{\hphantom{\textsuperscript{*}}}r<{\hphantom{\textsuperscript{*}}}rrrrr@{}}
    \toprule
     & \multicolumn{4}{c}{ROC-AUC} & PR-AUC & Acc. & Prec. & Rec. & F1 \\
    \cmidrule(lr){2-5}\cmidrule(l){6-10}
    Algorithm & 2020 & 2021 & 2022 & Mean & \multicolumn{5}{c}{Mean of the three test years} \\
    \midrule
    \multicolumn{10}{@{}l}{TAB (structured data)} \\
    \enspace Logistic regression & 0.816 & 0.749 & 0.762 & 0.775 & 0.375 & 0.799 & 0.408 & 0.366 & 0.371 \\
    \enspace Random forest & 0.811 & 0.747 & 0.765 & 0.774 & 0.386 & 0.807 & 0.434 & 0.390 & 0.396 \\
    \enspace XGBoost & 0.809 & 0.741 & 0.765 & 0.772 & 0.385 & 0.804 & 0.423 & 0.390 & 0.390 \\
    \enspace LightGBM & 0.811 & 0.743 & 0.762 & 0.772 & 0.387 & 0.806 & 0.432 & 0.396 & 0.398 \\
    \enspace MLP & 0.811 & 0.693 & 0.762 & 0.756 & 0.366 & 0.801 & 0.410 & 0.385 & 0.381 \\
    \enspace \textit{Mean of the five algorithms} & 0.812 & 0.735 & 0.763 & 0.770 & 0.380 & 0.803 & 0.421 & 0.385 & 0.387 \\
    \midrule
    \multicolumn{10}{@{}l}{EMB (textual data)} \\
    \enspace Logistic regression & 0.809 & 0.770 & 0.794 & 0.791 & 0.399 & 0.810 & 0.446 & 0.398 & 0.405 \\
    \enspace Random forest & 0.808 & 0.771 & 0.789 & 0.789 & 0.401 & 0.811 & 0.446 & 0.409 & 0.411 \\
    \enspace XGBoost & 0.810 & 0.759 & \textbf{0.806} & 0.792 & 0.412 & 0.814 & 0.459 & 0.423 & 0.424 \\
    \enspace LightGBM & 0.815 & 0.769 & 0.798 & 0.794 & 0.413 & 0.814 & 0.457 & \textbf{0.426} & 0.424 \\
    \enspace MLP & 0.776 & 0.742 & 0.782 & 0.766 & 0.390 & 0.809 & 0.441 & 0.400 & 0.404 \\
    \enspace \textit{Mean of the five algorithms} & 0.804 & 0.762\rlap{\textsuperscript{*}} & 0.794\rlap{\textsuperscript{*}} & 0.786\rlap{\textsuperscript{*}} & 0.403 & 0.812 & 0.450 & 0.411 & 0.414 \\
    \midrule
    \multicolumn{10}{@{}l}{TAB+EMB (combined data)} \\
    \enspace Logistic regression & 0.809 & 0.770 & 0.794 & 0.791 & 0.400 & 0.810 & 0.448 & 0.399 & 0.407 \\
    \enspace Random forest & 0.812 & 0.771 & 0.791 & 0.791 & 0.408 & \textbf{0.815} & 0.459 & \textbf{0.426} & 0.425 \\
    \enspace XGBoost & \textbf{0.817} & \textbf{0.776} & 0.799 & \textbf{0.797} & \textbf{0.426} & \textbf{0.815} & \textbf{0.464} & \textbf{0.426} & \textbf{0.428} \\
    \enspace LightGBM & 0.801 & \textbf{0.776} & 0.800 & 0.792 & 0.416 & 0.811 & 0.447 & 0.408 & 0.411 \\
    \enspace MLP & 0.801 & 0.744 & 0.773 & 0.773 & 0.397 & 0.807 & 0.437 & 0.395 & 0.400 \\
    \enspace \textit{Mean of the five algorithms} & 0.808 & 0.767\rlap{\textsuperscript{*}} & 0.791\rlap{\textsuperscript{*}} & 0.789\rlap{\textsuperscript{*}} & 0.409 & 0.812 & 0.451 & 0.411 & 0.414 \\
    \midrule
    \multicolumn{10}{@{}l}{Zero-shot (LLM)} \\
    \enspace Gemma~3 (4B) & 0.454 & 0.485 & 0.517 & 0.485 & 0.171 & 0.727 & 0.165 & 0.136 & 0.145 \\
    \enspace DeepSeek-V4.1-Flash (763B) & 0.523 & 0.544 & 0.537 & 0.534 & 0.237 & 0.768 & 0.306 & 0.264 & 0.274 \\
    \midrule
    \multicolumn{10}{@{}l}{Benchmark} \\
    \enspace Random ranking & 0.500 & 0.500 & 0.500 & 0.500 & 0.173 & 0.729 & 0.173 & 0.149 & 0.155 \\
    \bottomrule
  \end{tabular*}
  \par\smallskip
  \noindent\parbox{\textwidth}{\scriptsize \textsuperscript{*}\,Gain in ROC-AUC over TAB of the mean of the five algorithms significant at $q<0.05$, where $q$ is the two-sided $p$-value of a paired, stratified bootstrap of the test tenders (2,000 replicates per year), adjusted with the Benjamini--Hochberg false discovery rate over the eight tests. Gain ($q$) of EMB over TAB: $-0.008$ (0.481) in 2020, $+0.027$ (0.021) in 2021, $+0.030$ (0.005) in 2022 and $+0.017$ (0.008) on average; of TAB+EMB over TAB: $-0.004$ (0.751), $+0.033$ (0.008), $+0.028$ (0.005) and $+0.019$ (0.005). Gains computed before rounding.}
\end{table}

Table~\ref{tab:main} shows the results for every algorithm and feature set across the three test years. In 2021 and 2022, all five algorithms achieve a higher ROC-AUC with document embeddings (EMB and TAB+EMB) than with tabular data alone (Table~\ref{tab:main}). The bootstrap tests (note to Table~\ref{tab:main}) confirm this: in 2020 neither difference is significant (EMB vs. TAB $q = 0.481$ and  TAB+EMB vs. TAB $q = 0.751$), whereas in 2021 and 2022 all four gains in ROC-AUC range between $+0.027$ and $+0.033$ and are significant ($q \leq 0.021$). This pattern may result from the small size of the training set in 2019 (1,070 tenders), which was even smaller than the 2020 test set (1,167 tenders; Table~\ref{tab:sample}). The average ROC-AUC for tabular data alone is 0.770. Using document embeddings improves the average ROC-AUC across all models to 0.786, and combining both increases it slightly to 0.789 (Table~\ref{tab:main}). Both differences, +0.017 and +0.019, remain significant after false discovery rate correction (see note to Table~\ref{tab:main}). Once document embeddings are used, including (TAB+EMB) or excluding (EMB only) the structured data does not affect performance much. This suggests that most of the information contained in tabular data is already contained in the documents, so combining them is redundant. 

From 2020 to 2021, the ROC-AUC declines for every algorithm and feature set (Table~\ref{tab:main}). In 2022, the models with embeddings come close to their 2020 level, while those with only TAB remain well below it (0.763 vs.\ 0.812 on average). This may be driven by Covid-related shocks that led to a concentration of single bidding in sectors with urgent procurements, such as pharmaceutical equipment.\footnote{Procurement procedures during the pandemic were often accelerated, leading to increases in corruption risk across EU member states~\cite{fazekas_public_2026}.} Models trained on 2019--2020 might extrapolate this sector-specific concentration into 2021, despite slowly fading pandemic effects and increasing heterogeneity within sectors. TAB models, which contain sector information explicitly, appear to be the most sensitive to this; the MLP on TAB drops the most, from 0.811 to 0.693. Overall, the results in Table~\ref{tab:main} show that the performance depends much more on the features than the algorithm. Besides MLP, which produces more variable results, the mean ROC-AUC difference between algorithms within the same feature set is no more than 0.003 for TAB (0.772--0.775), 0.005 for EMB (0.789--0.794) and 0.006 for TAB+EMB (0.791--0.797).
Like ROC-AUC, the other metrics in Table~\ref{tab:main} suggest that the feature sets are on average ranked as $\mathrm{TAB} < \mathrm{EMB} \leq \mathrm{TAB} + \mathrm{EMB}$ across the five algorithms. For example, the PR-AUC increases from 0.380 (TAB) to 0.403 (EMB) and 0.409 (TAB+EMB), while the F1 score rises from 0.387 (TAB) to 0.414 (EMB and TAB+EMB).

From an operational perspective, all trained models perform far better than chance at ranking single-bid tenders, making them useful for ex-ante screening. With TAB+EMB, the PR-AUC of the five algorithms ranges from 0.397 to 0.426 -- 2.3 to 2.5 times higher than a random ranking (0.173). Similarly, when flagging the highest-risk tenders, 45\% of them end up receiving a single bid, compared to 17\% in random selection. Zero-shot classification performs close to chance (see Table~\ref{tab:main}): Gemma~3 (4B) performs slightly worse than random (with a recall of 0.136 and a precision of 0.165, against 0.149 and 0.173), achieving a mean AUC of 0.485. DeepSeek-V4.1-Flash achieves 0.534, which is still far below the 0.770 achieved by models trained only on structured data (TAB). This illustrates that large language models are more useful for encoding document information for supervised algorithms than for directly classifying single bidding risk.

Table~\ref{tab:by_sector} presents results by sector (CPV code) and highlights those in which the models have significant results (in bold). The table only reports sectors that represent at least 2\% of Estonian tenders in 2019--2022 and groups the remaining ones under \textit{`other sectors'}. Our results demonstrate that the predictive power of the textual data is concentrated in certain sectors that have a substantial gain in ROC-AUC, notably sectors 71 (Architecture and Engineering), 72 (IT Services), 90 (Sewage, refuse, cleaning) and 50 (Repair and Maintenance). In these four sectors, the gains are eight to twelve times higher than the overall gain for \textit{`all test tenders'}. For the five remaining sectors presented in Table~\ref{tab:by_sector}, the differences are not significant.

\begin{table}[tb]
  \caption{Results by sector, mean of the five algorithms: ROC-AUC with bootstrap tests against TAB, PR-AUC and flagged tenders}
  \label{tab:by_sector}
  \scriptsize
  \setlength{\tabcolsep}{3pt}
  \begin{tabular*}{\textwidth}{@{\extracolsep{\fill}}llrrr<{\hphantom{\textsuperscript{*}}}rrrr@{}}
    \toprule
     & & \multicolumn{3}{c}{ROC-AUC} & PR- & \multicolumn{3}{c}{Flagged tenders} \\
    \cmidrule(lr){3-5}\cmidrule(l){7-9}
    Sector (CPV) & Features & AUC & $\Delta$ & $q$ & AUC & Share & Prec. & Rec. \\
    \midrule
    45 Construction & TAB & 0.626 &  &  & 0.138 & 0.0\% & -- & 0.000 \\
    \enspace 1,649 tenders, 5.8\% single bid & EMB & 0.636 & +0.010 & 0.908 & 0.165 & 0.2\% & 0.527 & 0.017 \\
    \addlinespace[1pt]
    33 Medical, pharmaceutical & TAB & 0.541 &  &  & 0.538 & 97.3\% & 0.491 & 0.990 \\
    \enspace 170 tenders, 48.2\% single bid & EMB & 0.552 & +0.011 & 0.908 & 0.554 & 74.1\% & 0.506 & 0.778 \\
    \addlinespace[1pt]
    71 Architecture, engineering & TAB & 0.558 &  &  & 0.167 & 1.3\% & 0.083 & 0.013 \\
    \enspace 375 tenders, 8.5\% single bid & EMB & 0.738 & \textbf{+0.180} & 0.009\rlap{\textsuperscript{*}} & 0.353 & 1.2\% & 0.662 & 0.087 \\
    \addlinespace[1pt]
    72 IT services & TAB & 0.421 &  &  & 0.314 & 5.0\% & 0.000 & 0.000 \\
    \enspace 147 tenders, 27.9\% single bid & EMB & 0.621 & \textbf{+0.200} & 0.005\rlap{\textsuperscript{*}} & 0.470 & 17.3\% & 0.442 & 0.278 \\
    \addlinespace[1pt]
    79 Business services & TAB & 0.534 &  &  & 0.422 & 18.2\% & 0.396 & 0.216 \\
    \enspace 114 tenders, 32.5\% single bid & EMB & 0.526 & \(-\)0.008 & 0.908 & 0.383 & 18.2\% & 0.378 & 0.216 \\
    \addlinespace[1pt]
    90 Sewage, refuse, cleaning & TAB & 0.457 &  &  & 0.202 & 0.9\% & 0.611 & 0.040 \\
    \enspace 171 tenders, 11.7\% single bid & EMB & 0.705 & \textbf{+0.248} & 0.014\rlap{\textsuperscript{*}} & 0.316 & 3.4\% & 0.207 & 0.080 \\
    \addlinespace[1pt]
    39 Furniture, appliances & TAB & 0.641 &  &  & 0.309 & 0.6\% & 0.500 & 0.021 \\
    \enspace 134 tenders, 14.2\% single bid & EMB & 0.662 & +0.021 & 0.908 & 0.372 & 12.5\% & 0.214 & 0.189 \\
    \addlinespace[1pt]
    34 Transport equipment & TAB & 0.558 &  &  & 0.513 & 86.2\% & 0.433 & 0.893 \\
    \enspace 129 tenders, 41.9\% single bid & EMB & 0.564 & +0.006 & 0.908 & 0.521 & 56.0\% & 0.405 & 0.541 \\
    \addlinespace[1pt]
    50 Repair, maintenance & TAB & 0.610 &  &  & 0.543 & 24.1\% & 0.326 & 0.257 \\
    \enspace 69 tenders, 30.4\% single bid & EMB & 0.824 & \textbf{+0.214} & 0.005\rlap{\textsuperscript{*}} & 0.728 & 16.8\% & 0.711 & 0.390 \\
    \addlinespace[1pt]
    Other sectors & TAB & 0.582 &  &  & 0.411 & 30.9\% & 0.391 & 0.359 \\
    \enspace 690 tenders, 33.6\% single bid & EMB & 0.634 & \textbf{+0.053} & 0.026\rlap{\textsuperscript{*}} & 0.464 & 37.0\% & 0.441 & 0.485 \\
    \midrule
    All test tenders & TAB & 0.762 &  &  & 0.394 & 14.9\% & 0.420 & 0.360 \\
    \enspace 3,648 tenders, 17.4\% single bid & EMB & 0.783 & \textbf{+0.021} & 0.007\rlap{\textsuperscript{*}} & 0.427 & 14.9\% & 0.448 & 0.384 \\
    \bottomrule
  \end{tabular*}
  \par\smallskip
  \noindent\parbox{\textwidth}{\scriptsize Test years 2020--2022 together. Sectors: the CPV divisions with at least 2\% of all Estonian tenders (22{,}268 tenders in Opentender) in 2019--2022, in decreasing order of market share; Other sectors: all the remaining divisions. ROC-AUC on pairs of tenders of the same test year. $\Delta$: AUC of the feature set minus AUC of TAB; $q$: two-sided $p$-value from a paired, stratified bootstrap of the test tenders (2,000 replicates), adjusted with the Benjamini--Hochberg false discovery rate over the 22 tests of EMB and TAB+EMB against TAB; the TAB+EMB results, very similar to EMB, are not shown. \textsuperscript{*}\,and bold: $q<0.05$. PR-AUC: average precision of every test year, weighted by its single-bid tenders. Flagged tenders: in every test year the riskiest tenders are flagged, as many as the single-bid share of the training years; Share: share of the sector's tenders flagged; precision and recall are computed on these flags, precision as the mean of the algorithms that flag at least one tender of the sector (--: no tender of the sector flagged). Because the test years are pooled, the last rows differ slightly from Table~\ref{tab:main}.}
\end{table}

Within individual sectors, TAB ranks the tenders almost randomly. Its ROC-AUC ranges from 0.421 to 0.641 and is below 0.5 for IT services (0.421) and the waste and cleaning sector (0.457). However, across all tenders, TAB achieves a score of 0.762, which is higher than that of any individual sector. This suggests that much of the discriminatory power of the TAB models stems from their ability to distinguish between sectors rather than between individual tenders. This is where the textual data adds most value: the largest gains in ROC-AUC occur precisely where the structured data performs worst within the sector. For example, in architecture and engineering, ROC-AUC rises from 0.558 (TAB) to 0.738 (EMB) and in waste and cleaning from 0.457 (TAB) to 0.705 (EMB). 

Unlike structured data, the document embeddings can better distinguish single-bid tenders, even within the same sector. The flagged tenders show the practical consequence. For each test year, the highest-risk tenders are flagged until the single-bid share of the training years is reached (14.9\% of tenders). The `share' column of Table~\ref{tab:by_sector} reports the percentage of each sector's tenders that are flagged. Because TAB mostly separates sectors, its flags are highly concentrated: 97.3\% of medical tenders and 86.2\% of transport equipment tenders are flagged, but none in construction and very few in architecture and engineering or waste and cleaning. EMB models spread the flags more evenly across sectors and the shares fall to 74.1\% of tenders in the medical sector and rise from 5.0\% to 17.3\% in IT services, where recall goes from 0.000 to 0.278. In repair and maintenance, precision increases from 0.326 to 0.711. Threshold metrics by sector should therefore be read with care, as they largely reflect where the yearly threshold falls. In the medical sector, for example, TAB reaches a recall of 0.990 only because it flags almost every tender, while its ROC-AUC (0.541) is close to that of a random ranking. In the two sectors with the highest single-bid shares, medical and pharmaceutical products (48.2\%) and transport equipment (41.9\%), no feature set ranks tenders well. The AUC stays between 0.541 and 0.564 for TAB and EMB.

\section{Conclusion}
\label{sec:conclusion}

This study analyzes Estonian public procurement documents (\textit{hankepass}) to determine whether large language models can convert procurement documents into numerical representations in the latent space (\textit{embeddings}) that machine learning models can use to identify risk patterns. 

We focus on predicting single bidding, a widely recognized indicator of corruption risk. To train our models, we generated document embeddings using the LLM-based text representations Qwen3-Embedding-8B and compare their performance to structured public procurement data. The models based on text embeddings improve ex-ante predictions of single bidding. The average ROC-AUC increases from 0.770 to 0.786 when embeddings are used and from 0.770 to 0.789 when both feature sets are combined (TAB+EMB).

This improvement is significant from 2021 onwards after correcting for multiple testing and consistent across all five algorithms. We find that structured variables (TAB) primarily differentiate between sectors, while textual models better distinguish between tenders within the same sector by increasing ROC-AUC by up to 0.25. The largest performance improvements are in the service field, where most of the structured models perform close to chance. Both zero-shot classification models perform poorly (0.485 and 0.534). This suggests that the value of LLMs in this context lies in the generation of semantic embeddings for a supervised model rather than the classification task itself. 

Our approach has three main limitations. First, although single bidding is used extensively in the literature as a red flag for corruption risk, it primarily indicates low competition and not necessarily corruption. It can also result from structural causes, which may be internalized by the model. Second, our sample period includes the Covid-pandemic in which procurement processes have experienced many systemic and sector-specific shocks that complicate predictions. Finally, Estonia is a small, low-corruption country which reduces the sample and could inflate structural single bidding. Our results might not translate well to very different countries. 

Still, our approach demonstrates that procurement documents can contain important signals related to potential corruption risk. 
The algorithms can be used by supervisory authorities to identify potential single-bidding 2.6 times more likely than through random selection. This is particularly useful in sectors where models based solely on structured data might otherwise miss them. The results could be used as part of a human-in-the-loop approach to prioritize flagged tenders for manual monitoring and auditing. The approach can serve as an automated early warning system for corruption risk and optimize the impact of oversight activities, leading to greater overall compliance. Finally, it can serve as a starting point for further analysis in other countries. Self-declaration forms are standardized across EU member states in the form of the European Single Procurement Document (ESPD), which makes our approach easily applicable wherever procurement documents are accessible at scale. 

\begin{credits}
\subsubsection{\ackname} The research leading to these results received funding from the European Union under the European Commission’s Horizon Europe Programme for Research and Innovation, Grant Agreement number 101132483 (Project: BridgeGap). Views and opinions expressed are however those of the author(s) only and do not necessarily reflect those of the European Union or the granting authority, the European Commission. Neither the European Union nor the granting authority can be held responsible for them.
Generative AI was used to correct and improve the writing of this submission, focusing on grammar, spelling, punctuation, clarity, and fluency.

\end{credits}

\bibliographystyle{splncs04}
\bibliography{references}

\end{document}